\documentclass[a4paper,fleqn]{cas-dc}

\usepackage[authoryear,longnamesfirst]{natbib}
\usepackage[normalem]{ulem}
\usepackage{multirow}

\begin{document}

\shorttitle{OS-Omni}

\shortauthors{Lee et al.}

\title[mode=title]{OS-Omni: Optimal Selection of Geometric Features for \\ Unsupervised Omnidirectional Stereo Matching}

\author[1]{Jaemyeong Lee}
\ead{jm.lee@jbnu.ac.kr}
\author[1]{Eunjin Son}
\ead{eunjinson@jbnu.ac.kr}
\author[1]{Nuri Kim}
\ead{nuri.kim@jbnu.ac.kr}
\author[1]{Sang Jun Lee}
\cormark[1]

\ead{sj.lee@jbnu.ac.kr}


\affiliation[1]{
    organization={Department of Electronic and Information Engineering, Jeonbuk National University},
    city={Jeonju},
    country={Republic of Korea}
}



\cortext[1]{Corresponding author}

\begin{abstract}
For accurate 360-degree depth estimation, omnidirectional stereo matching (OSM) with multiple fisheye cameras is widely used in applications such as robot vision and 3D reconstruction. The wide field of view of fisheye cameras provides extensive visual coverage, but also creates regions observed by multiple cameras. In these multi-view overlapping regions, a scene point visible in one camera may be occluded or poorly observed in another due to viewpoint differences, making some camera pairs unreliable for correspondence estimation. Such unreliable views not only introduce ambiguous matching cues during feature aggregation, but also produce erroneous photometric supervision in unsupervised learning. 
We propose OS-Omni, an unsupervised OSM framework that addresses these two issues through optimal selection of camera views. For stereo matching, OS-Omni selects geometrically favorable views and adaptively aggregates their features to suppress unreliable correspondences. For unsupervised training, it further selects reliable target views for photometric reprojection, reducing the influence of occluded or inconsistent observations. Experiments on public omnidirectional stereo benchmarks demonstrate that OS-Omni consistently outperforms existing methods, with particularly strong improvements in multi-view overlapping and occluded regions. The code is available at [URL].
\end{abstract}

%

%


\maketitle


\section{Introduction}
\label{sec:introduction}

Accurate, low-cost depth estimation in 360-degree environments is crucial for robotic vision and 3D reconstruction, as reliable depth information supports safe navigation and faithful recovery of scene geometry, while sensing hardware costs can limit practical deployment. Deep learning-based depth estimation often relies solely on cameras due to their lower cost and wide accessibility, rather than on other sensors such as LiDAR. Stereo matching, a fundamental approach to depth perception, has been widely used to reconstruct 3D structure from image pairs captured by two cameras~\citep{Chang, Hirschmuller}. Omnidirectional stereo matching (OSM), which extends this concept to 360-degree environments, has recently attracted considerable attention~\citep{Won2019OmniMVS, Won2020end, Chen2023, Jiangromni, Son2025MDPOmni, Yang2026Omni}. This task leverages a setup of four fisheye cameras, each providing a wide field of view (FOV) that enables richer spatial information capture than conventional stereo systems. However, existing methods are limited by their reliance on dense ground-truth depth maps for supervised training, which typically require expensive sensors for acquisition.

\begin{figure}[pos=!htbp]
\centering
\includegraphics[width=\linewidth]{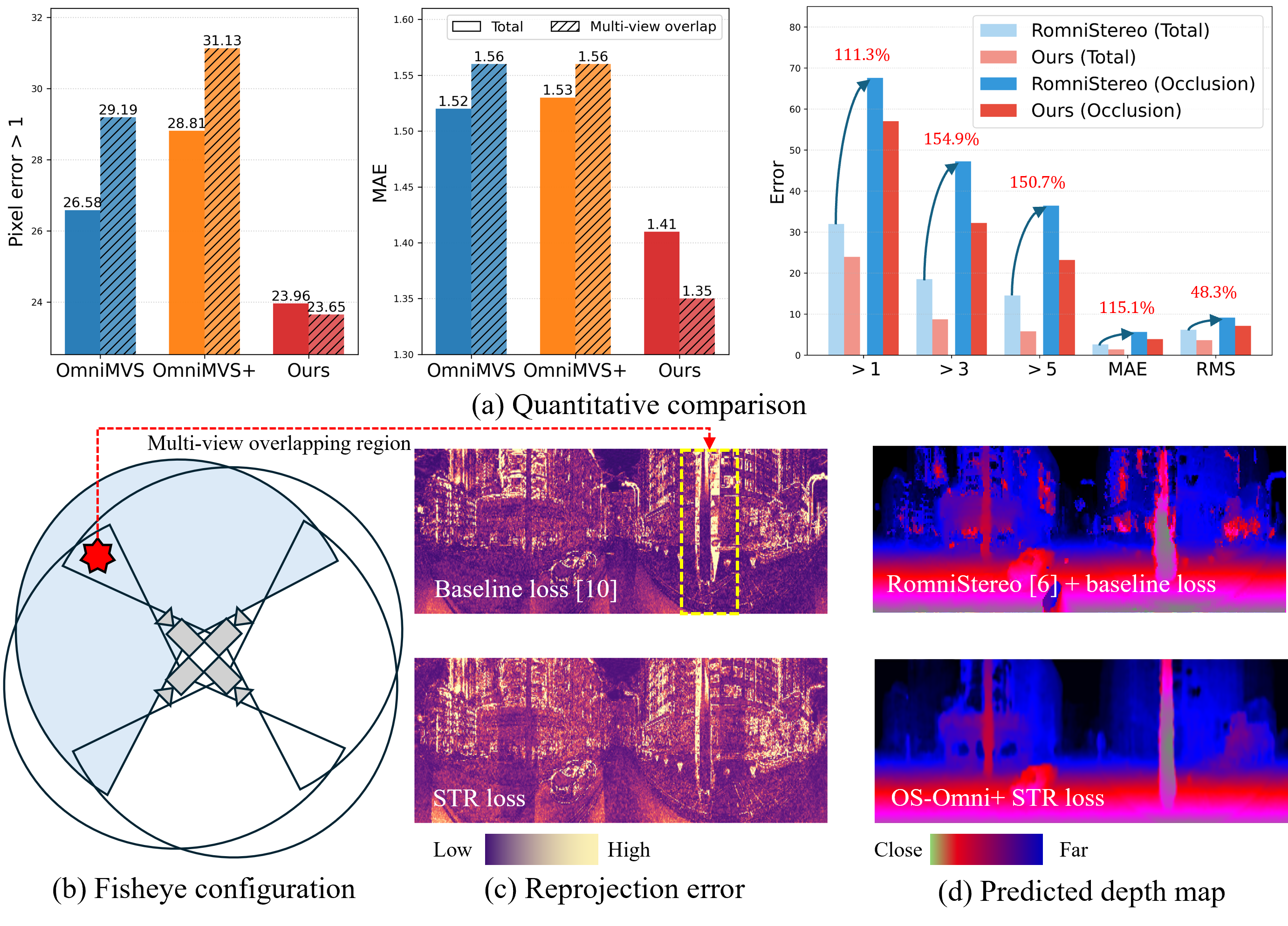}
\caption{Motivation of the proposed method.
(a) Performance degradation in multi-view overlapping and occluded regions for existing methods: the proposed method improves performance in such regions.
(b) Visualization of multi-view overlapping regions in the camera configuration.
(c) Reprojection error maps and (d) qualitative results from an unsupervised method.}
\label{fig:fig1}
\end{figure}

To reduce reliance on ground-truth depth data acquired using depth sensors, approaches~\citep{Lee2022, Chen2023} incorporating photometric constraints have been explored. \cite{Lee2022} proposed a semi-supervised OSM framework that incorporates a photometric loss as an additional training constraint. \cite{Chen2023} proposed an unsupervised OSM pipeline that stitches images from cameras facing opposite directions into panoramas and exploits photometric consistency between the two panoramas. In these configurations, the wide FOV of fisheye cameras creates regions where multiple views overlap, potentially introducing ambiguity in stereo matching. In particular, overlapping FOVs do not guarantee shared visibility, as scene points visible in one view may be occluded in another.

As shown in Fig.~\ref{fig:fig1}(b), the large FOV in an OSM system inevitably creates regions where three camera views overlap. We refer to these as multi-view overlapping regions. In such regions, geometric consistency constraints across multiple views conflict with one another. As shown in Fig.~\ref{fig:fig1}(a) left, existing methods~\citep{Won2019OmniMVS, Won2020end} suffer from performance degradation in multi-view overlapping regions, resulting in a higher $\mathrm{pixel \ error >1}$, which represents the percentage of pixels whose predicted depth index differs from the ground-truth by more than one index. 
Furthermore, occlusion patterns vary across different viewpoints, resulting in unequal visibility among the cameras. Fig.~\ref{fig:fig1} (a) right demonstrates that existing methods also exhibit degraded performance in occluded regions. This observation suggests that heavily occluded viewpoints and erroneous matching cues are detrimental to robust learning in multi-view overlapping regions. 

In this paper, we propose OS-Omni, an optimal camera selection-based unsupervised OSM framework tailored to multi-view overlapping regions. By leveraging the selected camera, the proposed framework effectively addresses matching ambiguities and improves matching reliability. OS-Omni consists of two components: a geometric selective feature fusion (GSFF) and a learned-view combination module (LVCM). GSFF constructs a matching guidance-aware feature volume for multi-view overlapping regions by selecting the best matched camera. For each view, the best camera selection~\citep{Meuleman} identifies the camera that offers the most suitable matching resolution across all depth hypotheses. Then, the target feature volumes in multi-view overlapping regions are fused by incorporating only information from the selected optimal camera. Subsequently, LVCM further refines the GSFF output through adaptive soft weighting, enhancing robustness to geometric hard selection, particularly in occluded regions.  

Furthermore, we introduce a selective target reprojection (STR) loss, a photometric constraint-based unsupervised loss for OSM, which optimizes the model by selecting the optimal target camera in multi-view overlapping regions. Given the predicted depth, the input images are warped into the equirectangular projection (ERP) images for each camera. For each view, the remaining cameras are treated as targets to compute the reprojection loss. However, as shown in Fig.~\ref{fig:fig1}(c), certain view pairs in multi-view overlapping regions may exhibit large reprojection errors due to occlusions, introducing ambiguity into the optimization process. In contrast, our STR loss selects the most reliable target view to reduce the adverse effects of occlusions, thereby effectively reducing the high errors in multi-view overlapping regions compared to the baseline loss~\citep{Lee2022}. As shown in Fig.~\ref{fig:fig1}(a), our proposed methods improve overall performance compared to the existing methods on the public datasets. Moreover, as shown in Fig.~\ref{fig:fig1}(d), OS-Omni with STR loss exhibits superior qualitative performance compared with existing methods.

To summarize, our contributions are as follows:
\begin{itemize}
    \item We propose OS-Omni, an unsupervised OSM network which effectively leverages the matching ambiguities in multi-view overlapping regions through two components: GSFF and LVCM. 
    \item We introduce an STR loss that advances practical unsupervised OSM, particularly by enabling selective optimization in multi-view overlapping regions. 
    \item Experimental results on public datasets demonstrate that the proposed method outperforms existing models in unsupervised settings.
\end{itemize}


\section{Related Work}
\label{sec:Related work}
\subsection{Stereo Matching}
A variety of stereo matching methods have been developed to reconstruct 3D scene geometry from input 2D images~\citep{Chang, Hirschmuller}. Recent advances in deep learning have substantially improved the matching quality~\citep{Xiong2026, Zhao2026, Wang2026, Zhang2026}. Stereo matching typically consists of four stages: initial cost computation, cost aggregation, disparity estimation, and disparity refinement. 
For omnidirectional depth estimation, several approaches have been studied using two cameras with a $360\,^{\circ}$ FOV arranged in horizontal or vertical configurations~\citep{Gao2017, Schonbein2014}.  
In contrast, ~\cite{Won2019SweepNet} proposed an omnidirectional stereo matching network for a four-fisheye camera rig, which performs matching by projecting the input images into the ERP domain via spherical sweeping~\citep{Im2016}. Subsequently, the quality of the inferred depth map is enhanced through post-processing with Semi-Global Matching~\citep{Hirschmuller}.

OmniMVS~\citep{Won2019OmniMVS} first introduced an end-to-end omnidirectional multi-view stereo matching framework based on four fisheye cameras. After extracting features from the input images, spherical sweeping is performed over all depth hypotheses to construct a cost volume. Then, the cost volume is processed by a 3D-CNN to predict the final depth map. Recently, RAFT-based iterative refinement has been adopted for omnidirectional stereo matching~\citep{Jiangromni, Yang2026Omni}. 
However, the orthogonal camera arrangement at 90-degree intervals introduces substantial viewpoint differences and occlusions, which hinder reliable feature matching. Moreover, the wide FOV of fisheye cameras creates regions where three views overlap, and matching reliability can vary across camera pairs due to differences in visibility. The aforementioned methods do not explicitly address camera-pair selection in these regions, leaving feature aggregation vulnerable to unreliable correspondences. In contrast, our method addresses these issues by geometrically selecting camera pairs that provide optimal matching resolution, thereby improving matching robustness in multi-view overlapping regions.

\subsection{Unsupervised Depth Estimation}
To address the high cost of labeling required for supervised training, unsupervised approaches for depth estimation have been extensively studied. Garg et al. introduced the first unsupervised pipeline for depth estimation based on photometric consistency constraints~\citep{Garg}. Furthermore, Godard et al. proposed a per-pixel minimum reprojection loss, which selects the smaller photometric loss between the forward and backward frames, to address occlusions across adjacent frames~\citep{Godard2019}. 
For omnidirectional unsupervised depth estimation, previous studies have employed photometric reconstruction losses in overlapping regions among six pinhole cameras arranged at $60^\circ$ intervals~\citep{Xu2022, Wei2023}. These studies demonstrate the effectiveness of cross-view photometric supervision for omnidirectional depth estimation. Our work considers a four-fisheye-camera configuration, where the wide FOV creates regions shared by multiple views. In these regions, occlusions can make photometric supervision unreliable for some camera pairs, motivating the selective use of target views during unsupervised training.

Unsupervised methods for stereo matching have also been actively investigated~\citep{Wenbin2021, Song2023}. Lee et al. incorporate photometric constraints into training for OSM within a semi-supervised framework~\citep{Lee2022}. Their approach does not explicitly address occlusion-induced inconsistencies in photometric supervision across camera pairs in overlapping regions created by the wide FOV. To address this limitation, we propose a fully unsupervised OSM framework with a STR loss that mitigates the influence of occluded views in multi-view overlapping regions.

\begin{figure*}[pos=!tp]
\centering
  \includegraphics[width=\textwidth]{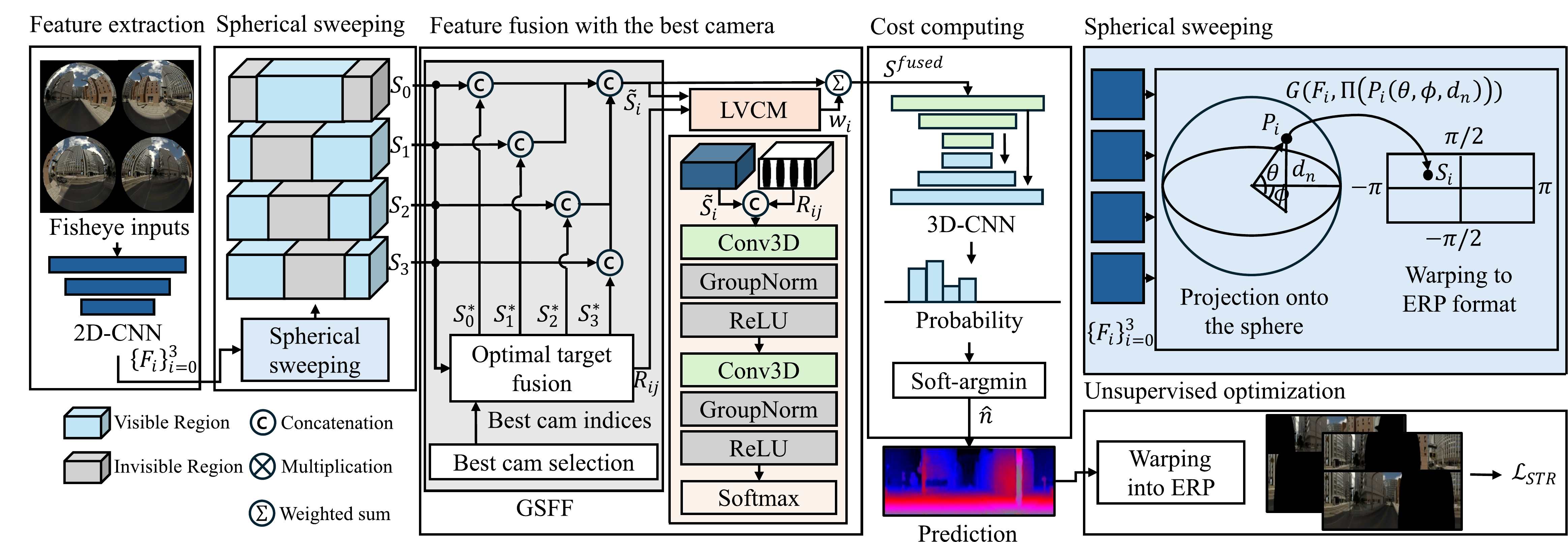}
  \caption{\textbf{Overall pipeline of the proposed OS-Omni}. The network consists of 2D feature extraction, spherical sweeping, feature fusion with the best camera, and cost computation using a 3D-CNN. The feature fusion stage consists of the proposed GSFF and an LVCM. Then, the unsupervised optimization with STR loss is performed to mitigate the occlusion in the multi-view overlapping regions.
  }
  \label{fig:fig2}
\end{figure*}

\section{Method}
The overall pipeline of the proposed OS-Omni is presented in Fig.~\ref{fig:fig2}. First, multi-view features are extracted from the input fisheye images via a 2D-CNN, followed by spherical sweeping to construct a spherical feature volume. Then, for each camera, GSFF geometrically selects the best target camera in a pixel-wise manner and fuses them to construct the fused spherical feature volume in multi-view overlapping regions. Subsequently, the proposed LVCM adaptively refines the GSFF-enhanced spherical feature volume through soft weighting, enabling more robust and stable matching. The fused spherical feature volume is fed into the 3D-CNN for cost computation. Finally, the network performs unsupervised optimization by selecting the most suitable cameras in multi-view overlapping regions. The detailed methodology is described in the following subsections. 

\subsection{Feature Extraction and Spherical Sweeping}
The fisheye feature maps $\{F_i\}_{i=0}^3$ extracted from the input images using a 2D-CNN are warped into spherical feature volumes $S_i$ in the ERP format through spherical sweeping, where $i=\{0,1,2,3\}$ correspond to the front, right, rear, and left cameras, respectively.
To this end, the 3D point $P(\theta, \phi, d_n)=\frac{1}{d_n}(cos(\theta)cos(\phi), sin(\theta), cos(\theta)sin(\phi))^T$ is transformed into each camera coordinate system using $T$:
\begin{equation}
  P_i=T_{rig}^{i}P,
  \label{eq:eq1}
\end{equation}
where  $\phi \in (-180\,^{\circ}, 180\,^{\circ})$ and $\theta \in (-90\,^{\circ}, 90\,^{\circ})$ and $T_{rig}^i$ is transform matrix from rig to camera coordinate. The inverse depth $d_n$ is uniformly sampled into $N$ discrete values between $d_{min}$ and $d_{max}$, which are predefined hyperparameters.
Subsequently, for all depth hypotheses, $F_i$ is projected into the ERP domain to construct $S_i$:
\begin{equation}
  S_i=G(F_i, \Pi(P_i)).
  \label{eq:eq2}
\end{equation}
$\Pi$ denotes the projection function that maps 3D points to 2D image coordinates, while $G$ represents a differentiable bilinear interpolation operator. Finally, $S_i$ are generated from all depth hypotheses and for each camera coordinate system, which is processed in the subsequent feature fusion stage. 

\begin{figure*}[pos=!tp]
\centering
  \includegraphics[width=14cm]{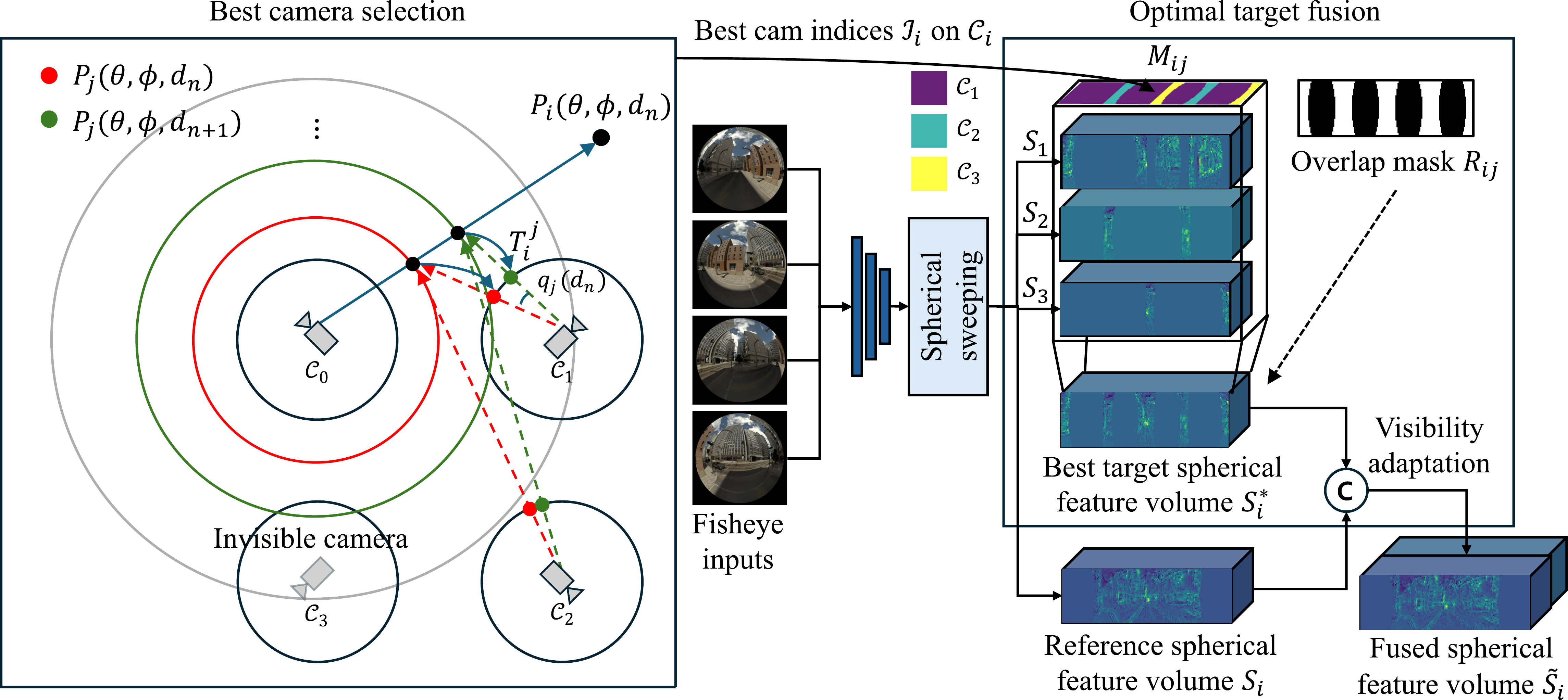}
  \caption{\textbf{Illustration of the GSFF.} The best camera selection is processed for all depth hypotheses to select the best camera indices which have the largest parallax resolution. This stage is performed with only the visible cameras which is cover the multi-view overlapping regions. Then, the optimal target fusion stage constructs fused spherical feature volume. 
  }
  \label{fig:fig3}
\end{figure*}

\subsection{Feature Fusion with the Best Camera}
For the $S_i$, each view contains regions that overlap with the other two cameras. In such regions, multiple candidate correspondences are simultaneously available during cost computation, making reliable matching more challenging. Therefore, it is crucial to select the optimal camera in the multi-view overlapping regions for reliable matching. To mitigate this problem, GSFF selects the best camera indices $\mathcal{I}_i$ for each camera $\mathcal{C}_i$ based on geometric calculations. Using $\mathcal{I}_i$, the feature volumes corresponding to the selected target views are combined to construct the best target feature volume $S_i^*$, which serves as a geometrically optimal-view prior. The resulting prior is then fused with the original spherical feature volume to guide subsequent matching.

Although geometric selection provides reliable matching guidance, the resulting geometric prior is determined solely by geometric relationships and remains fixed regardless of the image content. Consequently, the network may become overly dependent on this hand-designed prior. In particular, a geometrically preferred view may still provide unreliable feature correspondences due to occlusions, whereas another view may contain more reliable visual information. Therefore, allowing the network to adaptively determine the contribution of each view can further improve matching performance. To this end, the proposed LVCM learns view-wise reliability through a soft-weighting scheme, enabling the network to adaptively refine the geometric prior.

\subsubsection{Geometric Selective Feature Fusion}
The process of GSFF is illustrated in Fig.~\ref{fig:fig3}. The best camera selection is processed to generate $\mathcal{I}_i$. The key idea is that, for two points corresponding to consecutive depth hypotheses projected into the reference camera coordinate, the disparity is assumed to increase as the angle between their viewing rays from a target camera becomes larger. To this end, $P$ is transformed into each camera coordinate system using Eqn.~\ref{eq:eq1}.
Subsequently, $P_i$ is transformed into each target camera's coordinate:
\begin{equation}
  P_j(\theta, \phi, d_n)=T_{i}^{j} \cdot P_i(\theta, \phi, d_n), ~j \ne i,
  \label{eq:eq3}
\end{equation}
where $j$ is the index of the target camera. Then $P_j$ is normalized along its direction, and the angle between adjacent depth hypothesis intervals is calculated from the perspective of the target camera. 
\begin{equation}
  \hat{P}_j(\theta, \phi, d_n)=\frac{P_j(\theta, \phi, d_n)}{\|P_j(\theta, \phi, d_n)\|_2 },
  \label{eq:eq4}
\end{equation}
\begin{equation}
  q_{j}(d_n)=\arccos(\hat{P}_j(\theta, \phi, d_n)^\top \hat{P}_j(\theta, \phi, d_{n+1})),
  \label{eq:eq5}
\end{equation}
where $\hat{P}_j$ is the normalized point and $q_j(d_n)$ represents the angle between consecutive depth hypotheses $n$ and $n+1$ from the viewpoint of the $j$-th target camera. The target camera with the maximum angle is selected as optimal. Consequently, the optimal camera is selected for each reference view across all depth hypotheses, constructing $\mathcal{I}_i \in \{0,1,2,3\}^{N \times H \times W}$. The resulting indices represent the optimal matching candidates for each reference view.

Subsequently, we perform the optimal target fusion to construct $S_i^*$ using $\mathcal{I}_i$. By leveraging the resulting $S_i^*$, the model is guided to focus on matching views that provide better depth disambiguation at the given depth. To this end, we first generate the multi-view overlapping mask $R_{ij}$. Given $P(\theta, \phi, d_n)$, we compute its angular distance from the optical axis. Assuming $P(\theta, \phi, d_n)=[X, Y, Z]^\top$, the off-axis angle $\beta$ between $P(\theta,\phi,d_n)$ and the camera optical Z-axis, as well as $R_{ij}$ are computed as follows:
\begin{equation}
  \beta=\arccos(\frac{Z}{\sqrt{X^2 + Y^2 + Z^2}}),
  \label{eq:eq7}
\end{equation}
\begin{equation}
  R_{ij} =\mathbb{1} (\beta_{min} \le \beta_i \le \beta_{max} \cap \beta_{min} \le\beta_j \le \beta_{max}),
  \label{eq:eq8}
\end{equation}
where $\mathbb{1}$ denotes the indicator function, and $\beta_{min}$ and $\beta_{max}$ are $90\,^{\circ}$ and $\frac{\text{FOV}}{2}\,^{\circ}$, respectively. Then, when given $\mathcal{I}_i$ and $S_i$, the best target features for each reference are one-hot masked on the $R_{ij}$:
\begin{equation}
  M_{ij}=\begin{cases}
      1 & \text{if} ~\mathcal{I}_i=j \\
      0 & \text{otherwise},
  \end{cases}
  \label{eq:eq9}
\end{equation}
\begin{equation}
  S_i^*=\sum_{j \ne i}S_j \odot M_{ij} \odot R_{ij}.
  \label{eq:eq10}
\end{equation}
Then, $S_i$ and $S_i^*$ within the valid FOV are concatenated to generate $\tilde{S}_i$, a combined spherical feature volume that includes matching guidance for the reference view.

\begin{figure}[pos=!t]
\centering
  \includegraphics[width=\columnwidth]{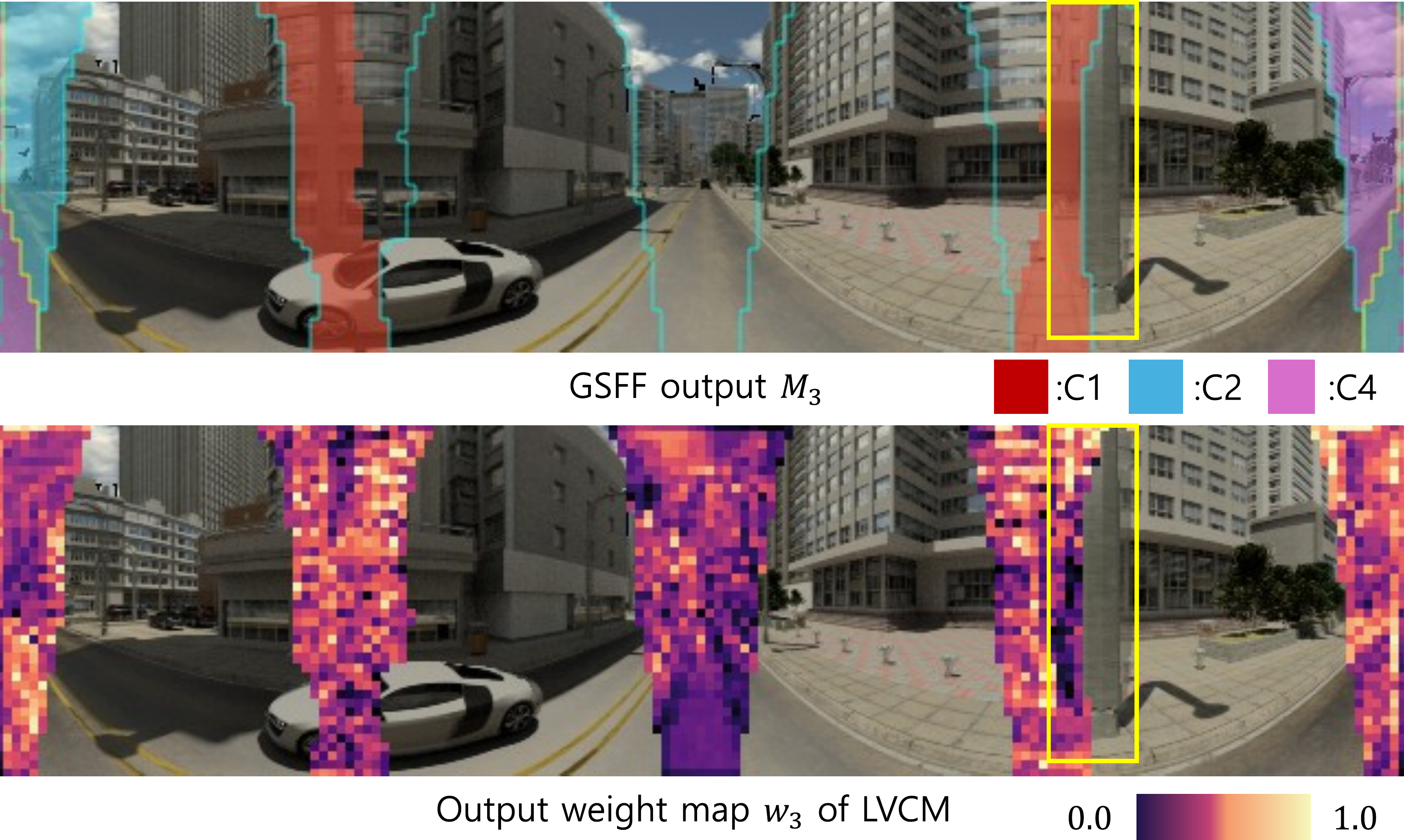}
  \caption{\textbf{Visualization of the output of GSFF and LVCM.} Top: the GSFF mask indicating the selected matching camera for each pixel of the rear camera view $\mathcal{C}_3$. Bottom: the corresponding fusion weights predicted by LVCM.
  }
  \label{fig:fig4}
\end{figure}

\subsubsection{Soft-weighting with LVCM}
GSFF effectively mitigates the multi-view overlap problem by providing a geometry-based matching prior. However, geometric preference does not always coincide with feature matching reliability in occluded regions.
Even if a target view is geometrically favorable, feature correspondences from that view can become unreliable due to occlusions.
To address this issue, LVCM learns view-wise reliability from image features. The estimated reliability is used to perform soft feature fusion, where mismatched view volumes are down-weighted while more reliable views are emphasized. This soft aggregation reduces the risk of relying on a single, unreliable viewpoint in occluded multi-view overlapping regions. As shown in Fig.~\ref{fig:fig2}, the LVCM produces view-wise weights $w_i$, which are subsequently used to form the fused feature volume $S^{fused} \in \mathbb{R}^{8C \times N \times H \times W}$\ through a weighted summation:
\begin{equation}
  S^{fused}=\sum_{i=1}^4w_i\tilde{S}_i.
  \label{eq:eq11}
\end{equation}
Then, $S^{fused}$ is fed into a 3D-CNN to perform cost computation. Finally, the predicted depth index $\hat{n}$ is obtained by applying soft-argmin to the output probability distribution.

Fig.~\ref{fig:fig4} visualizes the geometrically selected camera-pair mask produced by GSFF and the corresponding weight map predicted by LVCM for the rear camera $\mathcal{C}_3$. In the yellow-boxed region, GSFF selects $\mathcal{C}_1$ as matching view. However, occlusion caused by the pillar makes correspondences from this view unreliable. LVCM adaptively reduces the fusion weights in the occluded region based on image features, demonstrating how learned matching reliability complements the geometry-based prior.

\subsection{Per-pixel Unsupervised Optimization}
\subsubsection{Selective Target Reprojection Loss}
To enable unsupervised learning, STR loss is applied to the model. Similar to conventional unsupervised depth estimation methods, we leverage photometric consistency as a constraint. The network is optimized by minimizing $SSIM$ and $L1$ distance between the ERP reference and target images reprojected using the predicted depth map. The problem is that, for each reference camera in multi-view overlapping regions, some cameras may be occluded while others remain visible. 

The overall process of the STR loss calculation is illustrated in Fig.~\ref{fig:fig4}. Following~\cite{Lee2022}, we compute the photometric error $\mathcal{E}_{ij}$ between the reference and all targets. 
\begin{equation}
\mathcal{E}_{ij}=\frac{\alpha}{2}(1-SSIM(\hat{S_i},\hat{S_j}))+(1-\alpha)\|\hat{S_i}-\hat{S_j}\|.
\label{eq:eq12}
\end{equation}
In this formulation, $\alpha$ is set to 0.8, and $\hat{S}_i$ and $\hat{S}_j$ denote the warped ERP images using the predicted inverse depth for the reference and target view, respectively. Note that $\mathcal{E}_{ij}$ in certain view has high errors in occluded regions due to the differences in viewpoints driven by the camera configuration.

\begin{figure}[pos=!t]
\centering
  \includegraphics[width=\columnwidth]{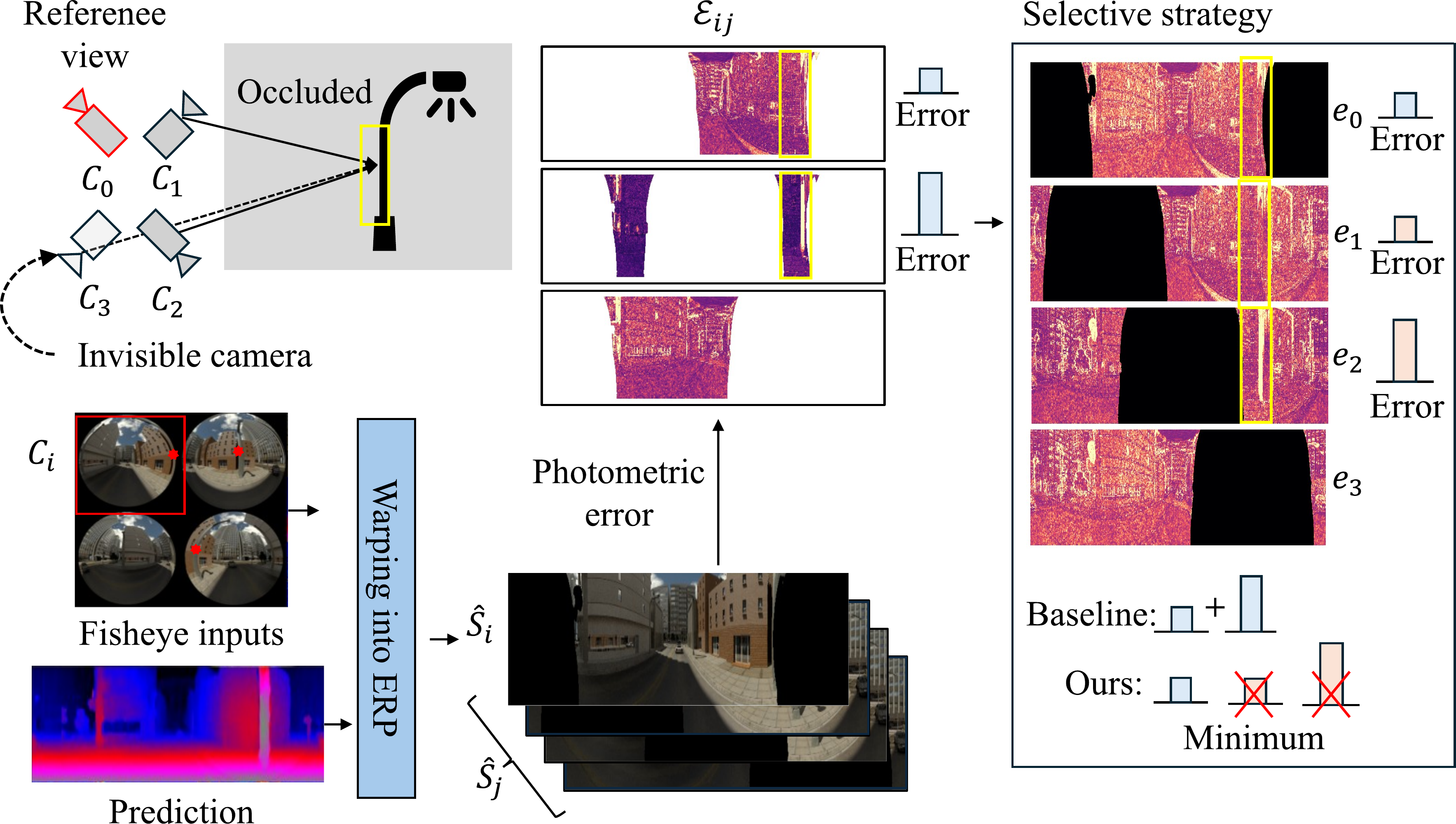}
  \caption{\textbf{Overview of the proposed STR loss.} Each camera is treated as the reference in turn, and the process is repeated across all views. 
  }
  \label{fig:fig5}
\end{figure}

On the other hand, our proposed STR loss addresses this problem with the selective strategy. First, the minimum value of the error is selected on a per-pixel basis. This process is formulated as the following equation:
\begin{equation}
e_i= \min_{\forall (i,j),~j \neq i} \mathcal{E}_{ij},
\label{eq:eq14}
\end{equation}
where $e_i$ represents the minimum reprojection error map computed across all views. In certain regions, $e_i$ of one camera also may show high errors due to occlusion, while other views may not be affected. Second, to mitigate the impact of occlusion by considering all views, we compute an additional minimum over all $e_i$.
\begin{equation}
  \mathcal{L}_{\text{STR}} 
= \min_{i} e_i.
  \label{eq:eq15}
\end{equation}
By performing selective optimization over all possible view pairs, the STR loss effectively mitigates occlusion in multi-view overlapping regions.

\subsubsection{Total Loss}
Similar to conventional unsupervised depth estimation methods, we employ an edge-aware smoothness loss~\cite{Godard2017} to enhance robustness in textureless and edge regions, as formulated in the following equation.
\begin{equation}
\mathcal{L}_{smooth}=|\partial_x \hat{D}|e^{-|\partial_x \bar{S}|} +|\partial_y \hat{D}|e^{-|\partial_y \bar{S}|},
  \label{eq:eq16}
\end{equation}
where $\hat{D}$ is the predicted depth map derived from the reciprocal of $\hat{d}$, while $\bar{S}$ denotes the panoramic image constructed by stitching together the ERP projections from all cameras. Accordingly, the final loss function is formulated as follows:

\begin{equation}
\mathcal{L}=\mathcal{L}_{STR}+\beta\mathcal{L}_{smooth},
  \label{eq:eq17}
\end{equation}
where the $\beta$ is set to $5.0$.

\section{Experimental Results}
\subsection{Datasets}
To evaluate the proposed method, we conduct experiments on the public dataset introduced by Won et al.~\cite{Won2019OmniMVS}. The dataset is a synthetic benchmark comprising five subsets: OmniThings, OmniHouse, Sunny, Sunset, and Cloudy. OmniThings contains $9,216$ RGB and ground-truth pairs for training and $1,024$ for testing, featuring common objects randomly placed with diverse poses. OmniHouse, which consists of realistic indoor environments, provides $2,048$ and $512$ pairs for training and testing, respectively. Sunny, Sunset, and Cloudy are realistic outdoor datasets that share the same data structure but differ in weather conditions. In our experiments, the model was trained from scratch on each dataset to evaluate its performance. 

\begin{table*}[t]
\centering
\small
\caption{Quantitative comparison on OmniThings, OmniHouse, and Sunny datasets. The best results are highlighted in bold, and the second-best results are underlined. For all evaluation metrics, lower values indicate better performance.}
\label{tab:quantitative_results}

\resizebox{\textwidth}{!}{
\begin{tabular}{l|ccccc|ccccc|ccccc||c}
\hline
Datasets
& \multicolumn{5}{c|}{OmniThings}
& \multicolumn{5}{c|}{OmniHouse}
& \multicolumn{5}{c||}{Sunny}
& Complexity \\
\hline
Metrics
& $\mathrm{>1}$ & $\mathrm{>3}$ & $\mathrm{>5}$ & $\mathrm{MAE}$ & $\mathrm{RMS}$
& $\mathrm{>1}$ & $\mathrm{>3}$ & $\mathrm{>5}$ & $\mathrm{MAE}$ & $\mathrm{RMS}$
& $\mathrm{>1}$ & $\mathrm{>3}$ & $\mathrm{>5}$ & $\mathrm{MAE}$ & $\mathrm{RMS}$
& GFLOPs \\
\hline

\multicolumn{16}{l}{\textit{Unsupervised methods}} &
\multicolumn{1}{c}{} \\
\hline

Sphere-stereo~\citep{Meuleman}
& 80.01 & 56.67 & 44.06 & 9.14 & 14.06
& 65.84 & 27.29 & 12.84 & 2.82 & 4.60
& 76.00 & 45.99 & 28.46 & 4.92 & 8.35
& -- \\

OmniMVS~\citep{Won2019OmniMVS}
& \textbf{57.26} & \uline{37.60} & \uline{30.15} & \uline{6.63} & \uline{11.65}
& \uline{21.66} & 7.92 & 4.94 & 1.29 & 2.87
& \uline{25.95} & \uline{9.02} & 5.89 & \uline{1.45} & 3.75
& 825.15 \\

OmniMVS+~\citep{Won2020end}
& 61.52 & 38.18 & 30.32 & 6.72 & \textbf{11.56}
& 23.19 & \uline{7.75} & \textbf{4.69} & \uline{1.27} & \textbf{2.80}
& 27.19 & 9.18 & \textbf{5.70} & 1.47 & \uline{3.73}
& 825.15 \\

RomniStereo~\citep{Jiangromni}
& 67.58 & 49.17 & 40.89 & 9.22 & 15.02
& 31.08 & 14.88 & 10.44 & 2.35 & 4.98
& 28.46 & 15.27 & 11.50 & 2.20 & 5.56
& 1207.00 \\

MDP-Omni~\citep{Son2025MDPOmni}
& 65.55 & 44.37 & 35.33 & 7.53 & 12.46
& 32.84 & 12.56 & 7.80 & 1.79 & 3.70
& 28.32 & 11.51 & 7.56 & 1.67 & 4.42
& 339.20 \\

PDF-Omni~\citep{Yang2026Omni}
& 58.39 & 40.37 & 32.97 & 7.15 & 12.24
& 23.92 & 9.95 & 6.45 & 1.47 & 3.28
& 47.20 & 25.46 & 14.90 & 2.61 & 5.31
& 3030.33 \\

\rowcolor{gray!15}
\textbf{OS-Omni (ours)}
& \uline{57.27} & \textbf{37.55} & \textbf{30.07} & \textbf{6.61} & \uline{11.65}
& \textbf{21.62} & \textbf{7.67} & \uline{4.76} & \textbf{1.26} & \uline{2.83}
& \textbf{23.96} & \textbf{8.75} & \uline{5.81} & \textbf{1.41} & \textbf{3.66}
& 826.80 \\

\hline
\end{tabular}
}
\end{table*}

\subsection{Implementation Details}
\label{subsec:imple}
The experiments were implemented in PyTorch and conducted on an NVIDIA RTX 6000 Ada GPU with 48 GB of memory. During training from scratch, the model was trained on OmniThings for 15 epochs with a learning rate of $5\times10^{-6}$, and on OmniHouse and Sunny for 20 epochs with a learning rate of $3\times10^{-5}$. The AdamW optimizer was used with a weight decay of $3\times10^{-5}$. The number of depth hypotheses was set to $N=192$, and the feature channel dimension is set to $C=32$. The predicted and ground-truth depth maps were cropped to a resolution of $H=160$ ($-\pi/4\le\phi\le\pi/4$) and $W=640$ ($-\pi\le\theta\le\pi$). The inverse depth range was defined by $d_{\max}=1/1.65$ and $d_{\min}=1/2^{52}$.

\subsection{Evaluation Metrics}
We evaluate the network performance using the same metrics as in OmniMVS+~\citep{Won2020end}. The evaluation metrics include the percentage of pixels with errors exceeding the threshold $t=1,3,5$, the mean absolute error (MAE), and the root mean squared error (RMS). When the network predicts the inverse depth index $\hat{n}$, the percentage error is computed according to following formulation:
\begin{equation}
Error=\frac{|n_{gt}-\hat{n}|}{N}\times 100,
  \label{eq:eq18}
\end{equation}
where $n_{gt}$ is the ground-truth depth index. Across all evaluation metrics, lower values correspond to better performance.

\begin{figure*}[pos=!tp]
\centering
  \includegraphics[width=\textwidth]{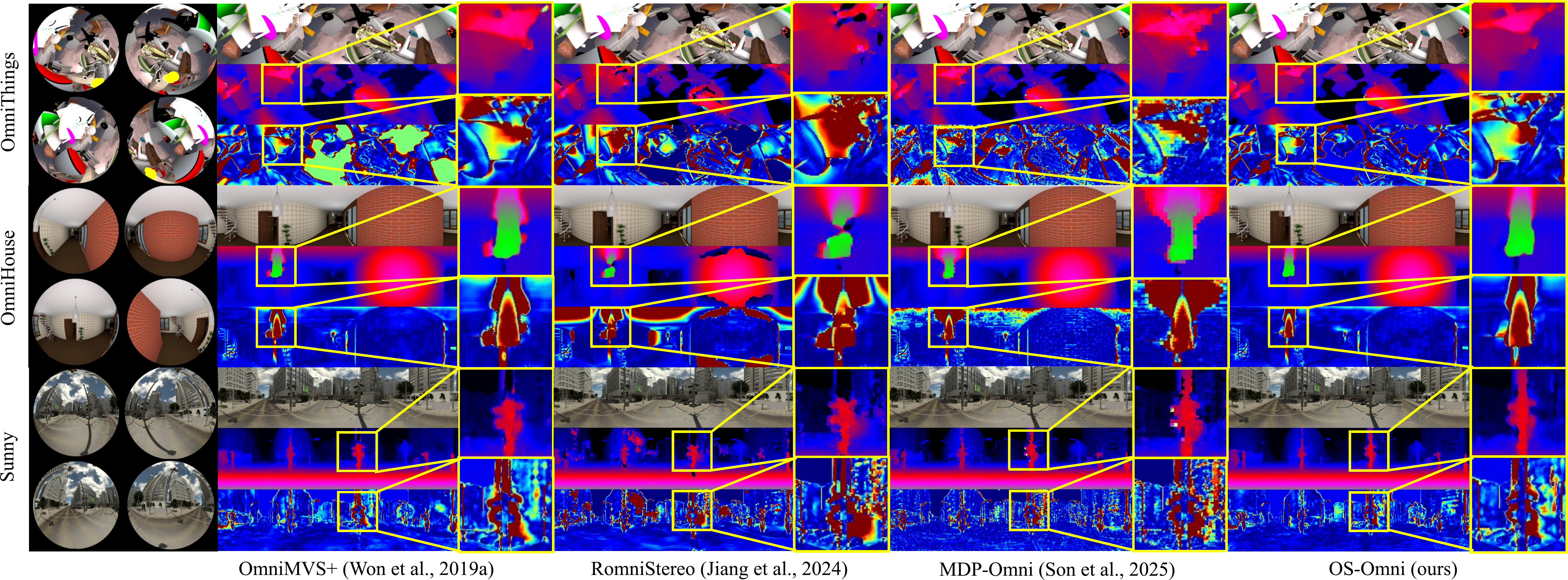}
  \caption{\textbf{Qualitative results on synthetic data.} The first column of each dataset shows the input fisheye images. In the remaining columns, each row presents, in order, the panoramic RGB image, the predicted inverse depth map, and the error map with respect to the ground truth. 
  }
  \label{fig:fig5}
\end{figure*}

\subsection{Experimental Results}
We evaluate the proposed model on the OmniThings, OmniHouse, and Sunny. Although \cite{Chen2023} proposed an unsupervised OSM framework, we were unable to reproduce their experiments due to the unavailability of source code and insufficient details on the experimental settings. Their method is therefore excluded from the comparison. All compared models were trained under identical settings with the proposed STR loss applied. Tab.~\ref{tab:quantitative_results} presents quantitative results, demonstrating that OS-Omni outperforms competing methods on most evaluation metrics across all datasets. On OmniThings, OS-Omni outperforms OmniMVS+ by $1.65\%$, $0.82\%$, and $1.64\%$ on the $\mathrm{>3}$, $\mathrm{>5}$, and MAE metrics, respectively. On OmniHouse, OS-Omni achieves a $6.77\%$ improvement over OmniMVS+ on the $\mathrm{>1}$ metric. For the outdoor driving dataset Sunny, it outperforms OmniMVS+ on all evaluation metrics except $\mathrm{>5}$, with a remarkable gain of $11.88\%$ on $\mathrm{>1}$. We further compare the computational complexity of each method in terms of GPU memory consumption and GFLOPs. Although OS-Omni is not the most lightweight model, it achieves the best quantitative performance while maintaining computational complexity comparable to OmniMVS and substantially lower than RomniStereo.

\begin{figure*}[t]
  \centering
  \includegraphics[width=\textwidth]{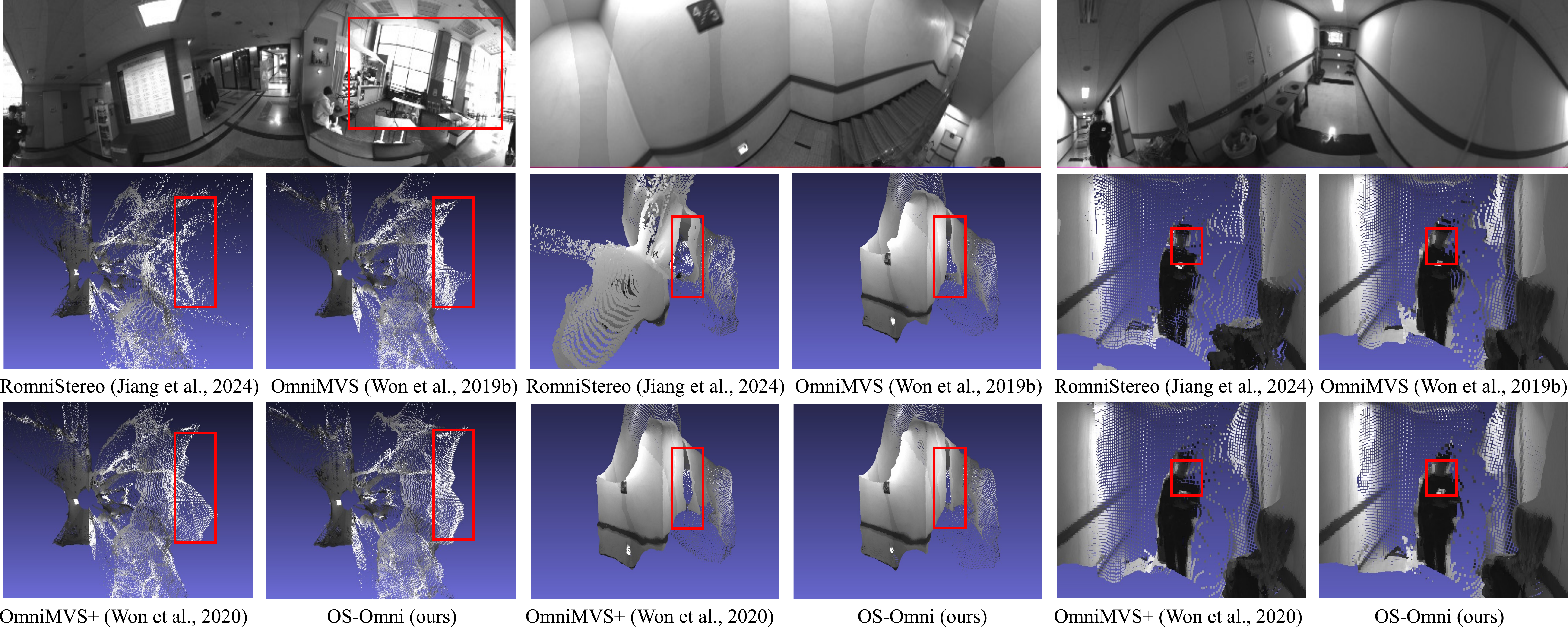}
  \caption{\textbf{Qualitative results on real-world data.} The first row shows panoramic RGB images from the public real-world dataset~\citep{Won2019OmniMVS}. Compared with existing methods, the 3D point clouds reconstructed from the depth predictions of the proposed OS-Omni exhibit more realistic scene structures and better preserve the underlying scene geometry. The red boxes indicate regions with noticeable improvements.
  }
  \label{fig:fig6}
\end{figure*}

Fig.~\ref{fig:fig5} presents a qualitative comparison among existing methods and the proposed model. Existing methods struggle to accurately estimate object boundaries in regions with frequent occlusions. In contrast, OS-Omni produces more accurate and geometrically consistent predictions in overlapping and occluded regions. 
Furthermore, we evaluated the model on a real-world dataset~\citep{Won2020end} using the weights pretrained on the OmniHouse dataset. Fig.~\ref{fig:fig6} presents the point clouds reconstructed from the predicted depth maps of different methods. 
The top-view visualization in the first example demonstrates that OS-Omni preserves the scene geometry more faithfully than the existing methods. In particular, the window region is reconstructed with a more planar and geometrically coherent surface, whereas previous methods introduce spurious protrusions and surface artifacts. The second example further demonstrates that OS-Omni more faithfully preserves the scene geometry than the existing methods.
In the last example, our method reconstructs object boundaries more clearly than the existing methods, suggesting improved robustness to occlusions.


We also conduct a cross-dataset evaluation to compare OS-Omni with existing methods. Tab.~\ref{tab:sunset_cloudy_pretrained} presents the quantitative results of models pretrained on Sunny and evaluated on Sunset and Cloudy, which are also outdoor driving datasets. The results indicate that our model consistently achieves superior performance on the majority of evaluation metrics. Compared with the strongest baseline, MDP-Omni, our model achieves relative reductions of $4.95\%$ and $9.00\%$ in the $\mathrm{>5}$ error metric on Sunset and Cloudy, respectively.

\begin{table}[t]
\centering
\small
\caption{Cross-dataset evaluation results on Sunset and Cloudy.}
\label{tab:sunset_cloudy_pretrained}

\resizebox{\columnwidth}{!}{
\begin{tabular}{l|ccc|ccc}
\hline
Datasets
& \multicolumn{3}{c|}{Sunset}
& \multicolumn{3}{c}{Cloudy} \\
\hline
Metrics
& $\mathrm{>5}$ & $\mathrm{MAE}$ & $\mathrm{RMS}$
& $\mathrm{>5}$ & $\mathrm{MAE}$ & $\mathrm{RMS}$ \\
\hline
\multicolumn{7}{l}{\textit{Pretrained on Sunny}} \\
\hline

OmniMVS~\citep{Won2019OmniMVS}
& 9.63 & 2.05 & 4.60
& 9.38 & 2.04 & 4.71 \\

OmniMVS+~\citep{Won2020end}
& 10.03 & 2.09 & 4.51
& 9.26 & 2.01 & 4.51 \\

RomniStereo~\citep{Jiangromni}
& 11.40 & 2.25 & 5.47
& 16.31 & 2.78 & 5.91 \\

MDP-Omni~\citep{Son2025MDPOmni}
& \uline{7.68} & \uline{1.80} & \uline{4.39}
& \uline{7.89} & \uline{1.77} & \uline{4.31} \\

PDF-Omni~\citep{Yang2026Omni}
& 21.19 & 3.17 & 5.76
& 19.57 & 3.33 & 6.26 \\

\textbf{OS-Omni (ours)}
& \textbf{7.30} & \textbf{1.77} & \textbf{4.20}
& \textbf{7.18} & \textbf{1.76} & \textbf{4.11} \\

\hline
\end{tabular}
}
\end{table}

\subsection{Ablation Study}
In this section, we present the ablation study to verify the effectiveness and contributions of the proposed methods. The experiment consists of two parts: (i) the proposed GSFF and LVCM and (ii) the STR loss. The experiments were performed under the same conditions as in Section~\ref{subsec:imple}.

\subsubsection{Feature Fusion with GSFF and LVCM}
\begin{figure}[pos=!t]
\centering
  \includegraphics[width=\columnwidth]{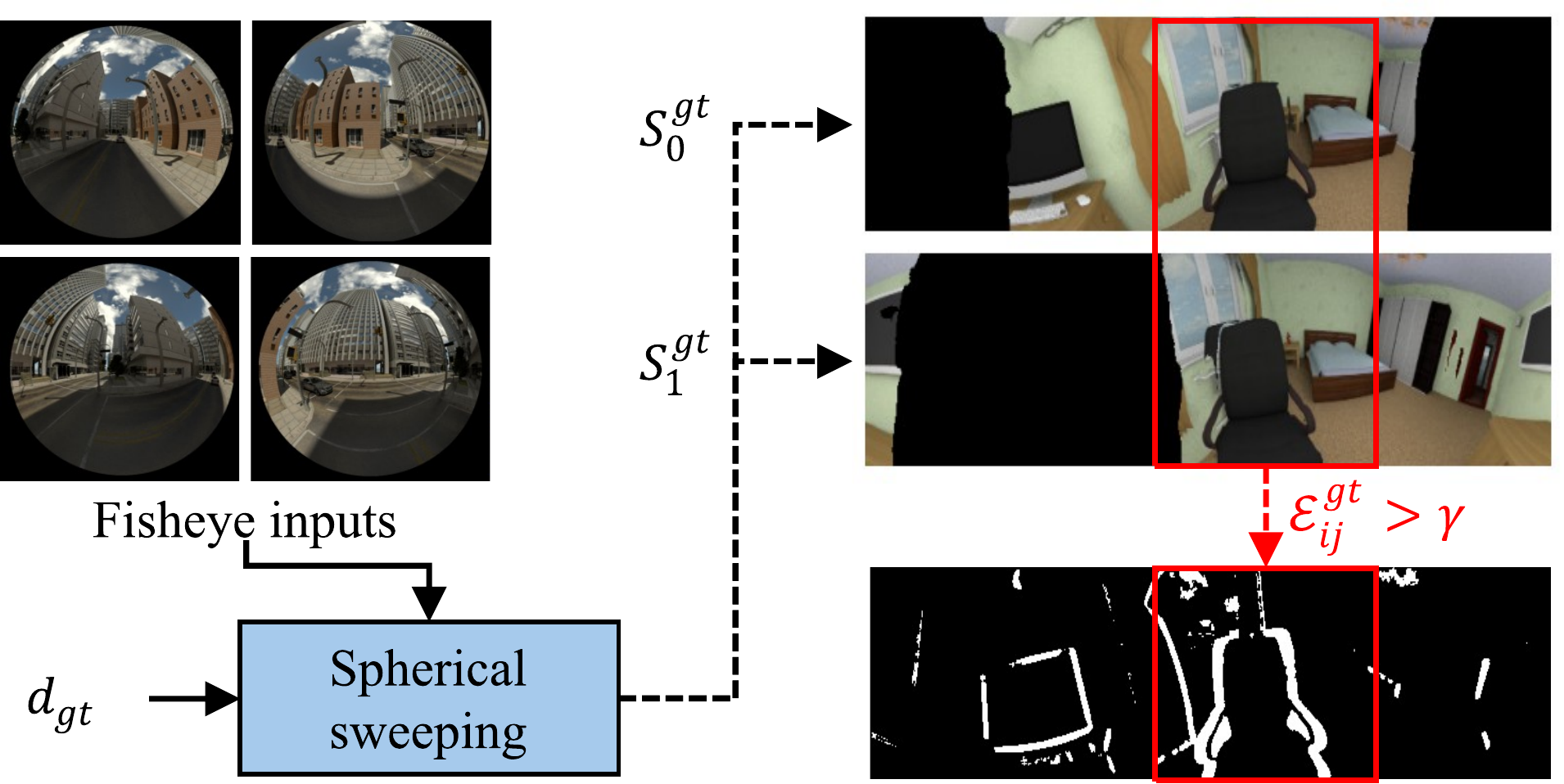}
  \caption{Illustration of the occlusion mask generation for evaluation. $S^{gt}$ denotes the ERP image obtained using Eqn.~\ref{eq:eq2} with the ground-truth depth map. $\mathcal{E}_{ij}^{gt}$ is the reprojection error on $S^{gt}$ across all camera pairs. $\gamma$ was empirically set to 2.0.}
  \label{fig:fig7}
\end{figure}

To validate the proposed GSFF and LVCM, we conducted an ablation study on these components. The evaluation was performed on both total and occluded regions. For the evaluation in occluded regions, an occlusion mask was generated using the ground-truth inverse depth map $d_{gt}$. Specifically, when projecting each view into another view, we assume that pixels with photometric error greater than a predefined threshold were considered as occlusion. This is described in Fig.~\ref{fig:fig7}.

\begin{figure}[pos=!t]
  \centering
  \includegraphics[width=\columnwidth]{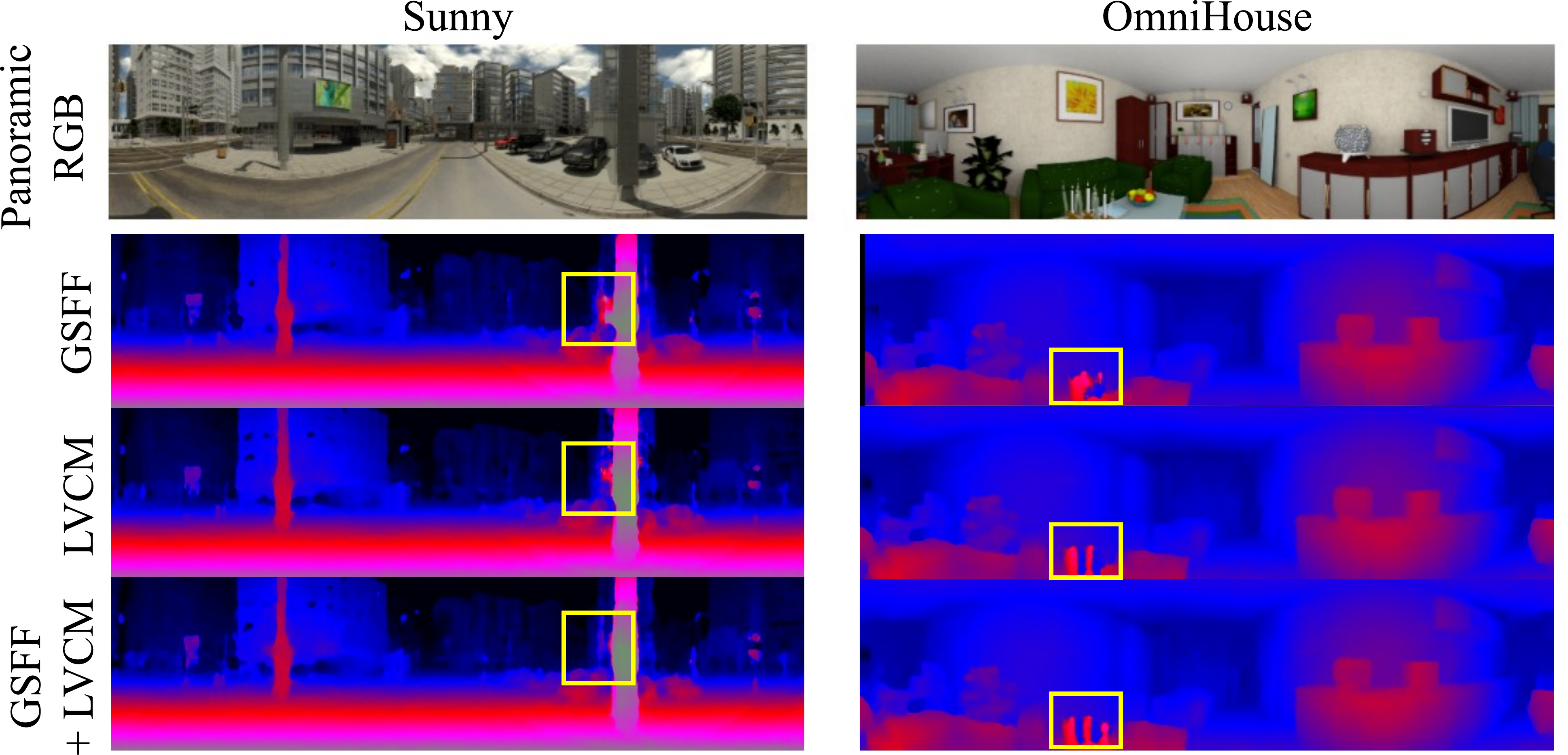}
  \caption{\textbf{Qualitative result of ablation study on the GSFF and LVCM.} The first row shows the panoramic rgb and the subsequent rows present the predictions obtained using only GSFF, only the LVCM, and the full model, respectively. The yellow boxes indicate regions with noticeable improvements.
  }
  \label{fig:fig8}
\end{figure}

Tab.~\ref{tab:ablation_GSFF_lvcm} presents the quantitative ablation results for the GSFF and the LVCM. The experimental results show that the best performance is achieved when both components are used together. In particular, on Sunny, the full model achieved $\mathrm{MAE}$ improvements of $4.63\%$ and $1.01\%$ in the occlusion, compared to the GSFF-only and LVCM-only settings, respectively. These gains are larger than the corresponding improvements of $2.76\%$ and $0.70\%$ observed in the total regions. This result demonstrates that the proposed GSFF and the LVCM are effective in handling occluded regions. In particular, on Sunny, which contains a larger number of occluded regions than OmniHouse, the proposed method achieved greater performance gains in such regions. This suggests that the proposed modules are particularly effective in handling occlusions. Fig.~\ref{fig:fig8} shows the qualitative ablation results. When using both GSFF and LVCM, the quality of depth maps in occluded regions is improved. Furthermore, finer structural details are estimated more accurately. These results validate the effectiveness of the geometric selection in GSFF and demonstrate that LVCM further enhances its effectiveness through complementary refinement.

\begin{table}[t]
\centering
\scriptsize
\caption{Ablation study of GSFF and LVCM.}
\label{tab:ablation_GSFF_lvcm}
\resizebox{\columnwidth}{!}{
\begin{tabular}{cc|ccc|ccc}
\hline
\multirow{2}{*}{GSFF}
& \multirow{2}{*}{LVCM}
& \multicolumn{3}{c|}{Sunny}
& \multicolumn{3}{c}{OmniHouse} \\
\cline{3-8}
&
& $\mathrm{>5}$ & $\mathrm{MAE}$ & $\mathrm{RMS}$
& $\mathrm{>5}$ & $\mathrm{MAE}$ & $\mathrm{RMS}$ \\
\hline

\multicolumn{8}{c}{\textbf{Total Region}} \\
\hline

$\checkmark$ &
& 5.95 & 1.45 & 3.78
& \uline{5.00} & 1.29 & 2.90 \\

& $\checkmark$
& \uline{5.86} & \uline{1.42} & \uline{3.69}
& 5.01 & 1.29 & \uline{2.88} \\

$\checkmark$ & $\checkmark$
& \textbf{5.81} & \textbf{1.41} & \textbf{3.66}
& \textbf{4.89} & \textbf{1.28} & \textbf{2.87} \\

\hline
\multicolumn{8}{c}{\textbf{Occlusion Region}} \\
\hline

$\checkmark$ &
& 24.15 & 4.10 & 7.52
& 31.27 & 5.08 & 7.75 \\

& $\checkmark$
& \uline{23.45} & \uline{3.95} & \uline{7.23}
& 31.27 & \uline{5.03} & \textbf{7.61} \\

$\checkmark$ & $\checkmark$
& \textbf{23.16} & \textbf{3.91} & \textbf{7.18}
& \textbf{31.15} & \textbf{5.02} & \textbf{7.61} \\

\hline
\end{tabular}
}
\end{table}

To evaluate the effectiveness of the proposed geometry-based camera selection method, we conducted an additional ablation study. Since the proposed selection method is geometry-based, it is important to compare it with alternative selection strategies. Therefore, we compared the proposed best-camera selection with three baselines: random, fixed, and appearance-based selection. For the fixed strategy, the camera immediately adjacent in the clockwise direction was selected as the target view. For the appearance-based strategy, the target view with the highest feature similarity to the reference view was selected.
As shown in Tab.~\ref{tab:selection_strategy}, the proposed method achieves the best performance on both OmniHouse and Sunny. These results indicate that, despite being hand-crafted, the proposed view selection strategy is the most effective among the considered alternatives for reducing matching ambiguities in multi-view overlapping regions, leading to more reliable feature matching and improved depth estimation performance.

\begin{table}[t]
\centering
\scriptsize
\caption{Ablation study on view-selection methods.}
\label{tab:selection_strategy}

\setlength{\tabcolsep}{3pt}

\resizebox{0.8\linewidth}{!}{
\begin{tabular}{c|ccc|ccc}
\hline
&
\multicolumn{3}{c|}{OmniHouse}
& \multicolumn{3}{c}{Sunny} \\
\hline
Strategy
& $\mathrm{>5}$ & $\mathrm{MAE}$ & $\mathrm{RMS}$
& $\mathrm{>5}$ & $\mathrm{MAE}$ & $\mathrm{RMS}$ \\
\hline

Random
& 4.98 & 1.31 & 2.91
& 6.01 & 1.42 & 3.76 \\

Fixed
& 5.11 & 1.31 & 2.90
& 5.87 & 1.42 & 3.72 \\

Appearance
& 5.54 & 1.41 & 3.09
& \textbf{5.81} & \textbf{1.41} & 3.67 \\

Ours
& \textbf{4.76} & \textbf{1.26} & \textbf{2.83}
& \textbf{5.81} & \textbf{1.41} & \textbf{3.66} \\

\hline
\end{tabular}
}
\end{table}

\begin{table}[t]
\centering
\scriptsize
\caption{Ablation results of selective strategy on reprojection loss.}
\label{tab:total_results}

\resizebox{\linewidth}{!}{
\begin{tabular}{cc|ccc|ccc}
\hline
\multirow{2}{*}{Method}
& \multirow{2}{*}{Selective}
& \multicolumn{3}{c|}{Sunny}
& \multicolumn{3}{c}{OmniHouse} \\
\cline{3-8}
&
& $\mathrm{>1}$ & $\mathrm{MAE}$ & $\mathrm{RMS}$
& $\mathrm{>1}$ & $\mathrm{MAE}$ & $\mathrm{RMS}$ \\
\hline

\multirow{2}{*}{OmniMVS~\citep{Won2019OmniMVS}}
&
& 26.58 & 1.52 & 3.85
& 23.49 & 1.35 & 2.96 \\
& $\checkmark$
& 25.95 & 1.45 & 3.75
& 21.66 & 1.29 & 2.87 \\
\hline

\multirow{2}{*}{OmniMVS+~\citep{Won2020end}}
&
& 28.81 & 1.53 & 3.82
& 25.29 & 1.38 & 2.95 \\
& $\checkmark$
& 27.19 & 1.47 & 3.73
& 23.19 & 1.27 & 2.80 \\
\hline

\multirow{2}{*}{RomniStereo~\citep{Jiangromni}}
&
& 32.00 & 2.63 & 6.18
& 29.65 & 2.22 & 4.81 \\
& $\checkmark$
& 28.46 & 2.20 & 5.56
& 31.08 & 2.35 & 4.98 \\
\hline

\multirow{2}{*}{MDP-Omni~\citep{Son2025MDPOmni}}
&
& 29.77 & 1.80 & 4.74
& 32.21 & 1.76 & 3.65 \\
& $\checkmark$
& 28.32 & 1.67 & 4.42
& 32.84 & 1.79 & 3.70 \\
\hline

\multirow{2}{*}{PDF-Omni~\citep{Yang2026Omni}}
&
& 53.05 & 3.07 & 5.69
& 24.31 & 3.00 & 4.75 \\
& $\checkmark$
& 47.20 & 2.61 & 5.31
& 23.92 & 1.47 & 3.28 \\
\hline

\multirow{2}{*}{OS-Omni (ours)}
&
& 25.04 & 1.47 & 3.75
& 24.04 & 1.35 & 2.94 \\
& $\checkmark$
& 23.96 & 1.41 & 3.66
& 21.62 & 1.26 & 2.83 \\
\hline

\end{tabular}
}
\end{table}

\begin{figure}[pos=!t]
  \centering
  \includegraphics[width=\columnwidth]{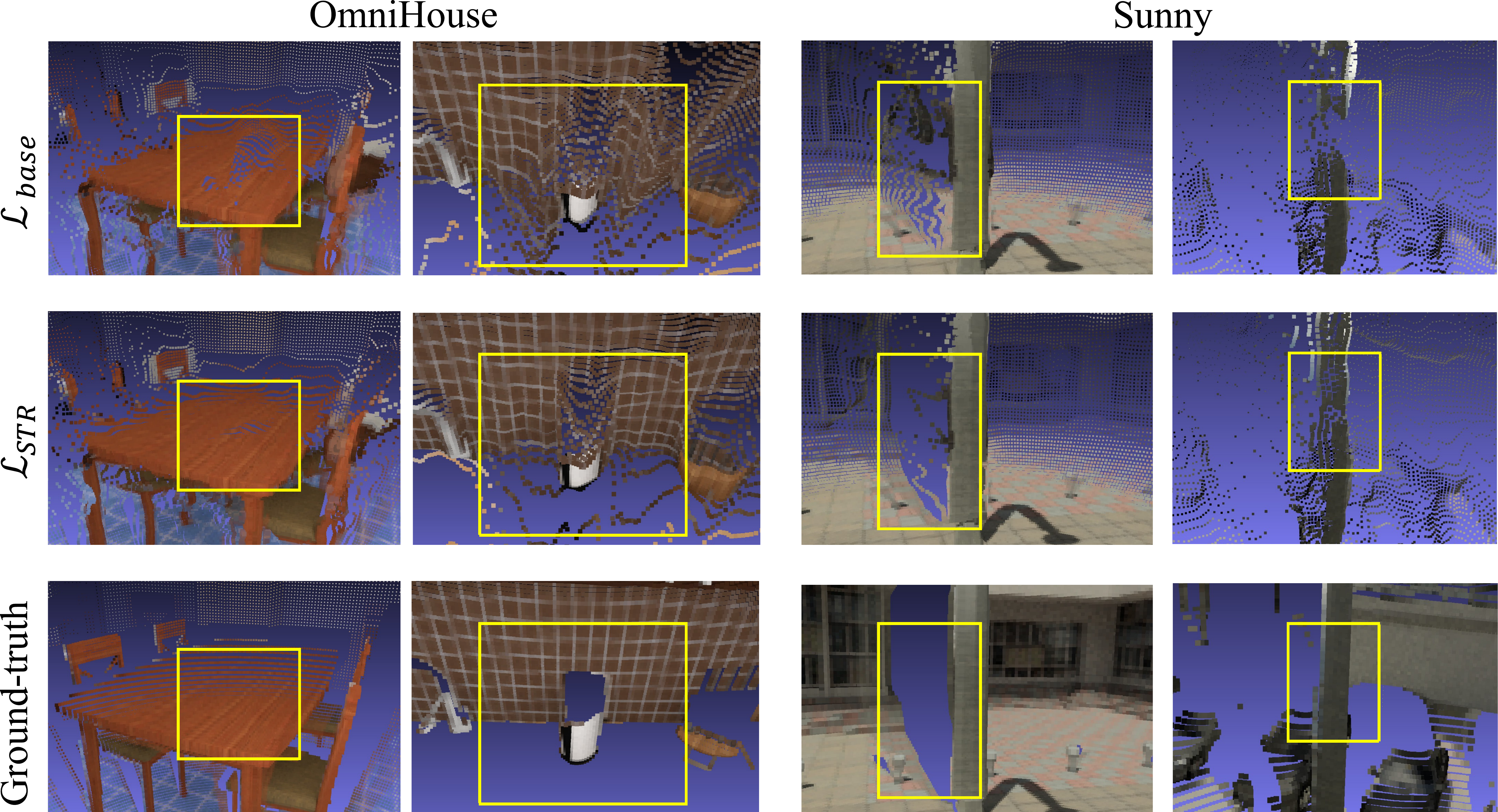}
  \caption{\textbf{Point cloud results.} Top: Back-projected point cloud from $\mathcal{L}_{base}$. Middle: From $\mathcal{L}_{STR}$. Bottom: Ground-truth point cloud. The results show that $\mathcal{L}_{STR}$ improves overall reconstruction quality.}
  \label{fig:fig9}
\end{figure}

\subsubsection{Selective Reprojection Loss}
To verify the effectiveness of the proposed selective strategy, we conduct an ablation study. For comparison, we set the loss function proposed by~\cite{Lee2022}, which is a version of $\mathcal{L}_{STR}$ without proposed selective method, as $\mathcal{L}_{base}$. We applied $\mathcal{L}_{STR}$ and $\mathcal{L}_{base}$ to existing methods and OS-Omni. Tab.~\ref{tab:total_results} summarizes the quantitative results. Across all models, $\mathcal{L}_{STR}$ consistently led to improved performance. Moreover, our model achieves the best performance even when applying $\mathcal{L}_{base}$, indicating that it remains effective regardless of the optimization method. 
Fig.~\ref{fig:fig9} qualitatively validates the benefit of our selective strategy through an ablation comparison within OS-Omni, showing improved overall 3D reconstruction quality and enhanced robustness against occlusion. This demonstrates that the proposed $\mathcal{L}_{STR}$ effectively mitigates matching errors in multi-view overlapping regions including occlusion-related issues, thereby improving overall performance.

\section{Conclusion}
In this paper, we propose OS-Omni, an unsupervised OSM framework designed to address matching ambiguities in multi-view overlapping regions. GSFF constructs a reliable feature volume for each camera. LVCM adaptively refines the fused spherical feature volume through soft weighting, enabling robust matching in occluded regions. Furthermore, the proposed STR loss provides effective supervisory signals for unsupervised optimization in multi-view overlapping regions. Extensive experiments demonstrate that OS-Omni outperforms existing methods, with particularly pronounced improvements in occluded regions.
\bibliographystyle{cas-model2-names}
\bibliography{cas-refs}
\end{document}